\documentclass[journal]{IEEEtran}
\usepackage{amsmath,amsfonts}
\usepackage{array}
\usepackage[caption=false,font=normalsize,labelfont=sf,textfont=sf]{subfig}
\usepackage{textcomp}
\usepackage{stfloats}
\usepackage{url}
\usepackage{verbatim}
\usepackage{graphicx}
\usepackage{cite}
\usepackage{booktabs}
\usepackage{multirow}
\usepackage[hidelinks]{hyperref}
\begin{document}
\bstctlcite{IEEEexample:BSTcontrol}

\title{WaMod: Visually Conditioned Weight-Aware Modulation for Vision-Language Models}

\author{Zhuoqun Zhang, Zhengqin Xu, Junxin Lu, and Dan Zeng
\thanks{This work was supported in part by the National Natural Science Foundation of China under Grant 62372284, and in part by the Special Project for High-Quality Industrial Development Promotion of Shanghai---Pilot Industry Innovation Development (AI Theme) Program of the Shanghai Municipal Commission of Economy and Informatization under Project No.~2025-GZL-RGZN-02057.
\textit{(Corresponding author: Dan Zeng.)}}
\thanks{Zhuoqun Zhang, Zhengqin Xu, Junxin Lu, and Dan Zeng are with Shanghai University, Shanghai 200444, China (e-mail: zhuoqunzhang001@163.com; x1436446591@gmail.com; junxinlu@shu.edu.cn; dzeng@shu.edu.cn).}
}

\maketitle
\begin{abstract}
Large-scale vision–language models have demonstrated strong cross-modal representation capabilities through large-scale image–text pre-training, yet effectively adapting them to downstream scenarios remains challenging.
Existing methods mainly adapt either the feature space through prompt learning or the parameter space through parameter-efficient fine-tuning, leaving feature-to-parameter interaction insufficiently explored.
Recent feature-conditioned methods bridge the two spaces, but their homogeneous adaptation assumption overlooks the structural heterogeneity across Transformer layers and weight types.
In this paper, we empirically identify these heterogeneous behaviors in visually induced parameter updates and formulate vision-language adaptation as a structure-aware parameter modulation problem.
We propose WaMod, a visually conditioned weight-aware modulation framework that directly transforms visual representations into structured low-rank updates for the text encoder.
To accommodate layer-dependent modulation strengths and weight-type-dependent update directions, we design a weight-aware modulator with a low-rank parameterization jointly indexed by layer and weight type, enabling flexible and fine-grained modulation while keeping the pre-trained backbone weights frozen.
Extensive experiments across diverse vision–language benchmarks demonstrate that WaMod achieves a 5.08\% relative improvement in overall harmonic mean over the average of the compared methods under base-to-novel generalization, while exhibiting strong generalization across datasets and domain shifts.
\end{abstract}


\section{Introduction}
\IEEEPARstart{V}{ISION}–language models \cite{CLIPradford2021learning, ALIGNjia2021scaling, Blipli2022blip} align visual perception with linguistic semantics through large-scale pre-training on image–text pairs, acquiring broad semantic coverage and strong generalization capabilities across a wide range of vision tasks. 
However, such generalization is far from universal. When deployed in practical settings, vision–language models often exhibit notable performance degradation under distribution shifts induced by scene variations\cite{DomainVersehou2025domainverse, CPSR-CLIPqian2025cpsr} or domain changes\cite{tang2024learning}. This phenomenon reveals a fundamental tension in multi-modal adaptation. Although pre-training embeds rich cross-modal knowledge into the model, reactivating and restructuring this knowledge to accommodate new environments remains a non-trivial challenge.

\begin{figure}[!t]
\centering
\includegraphics[width=0.78 \columnwidth]{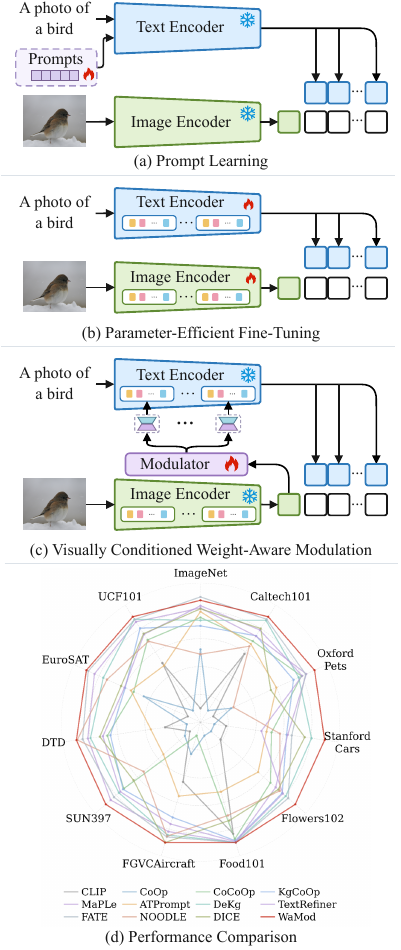}
\caption{
Comparison of different adaptation paradigms for vision-language models.
(a) Prompt learning adapts the model in the feature space through learnable prompt representations.
(b) Parameter-efficient fine-tuning (PEFT) adapts the model in the parameter space via lightweight trainable modules or updates.
(c) WaMod establishes direct feature-to-parameter interaction by transforming visual representations into structured parameter updates for modulating the text encoder.
(d) Performance comparison with the baselines in Table~\ref{table1} in terms of HM across the 11 benchmark datasets, demonstrating the strong and balanced generalization ability of WaMod.
}
\label{Fig1}
\end{figure}

Existing adaptation strategies for vision-language models are mainly built upon feature-space adaptation or parameter-space adaptation. Feature-space methods, particularly prompt learning \cite{CoOpzhou2022learning, VPTjia2022visual}, adjust model behavior by introducing learnable context representations while keeping the backbone parameters frozen. As illustrated in Fig.~\ref{Fig1}(a), these methods steer the input representations toward task-relevant semantics and have demonstrated strong adaptation ability across downstream scenarios\cite{xing2024dual, guo2025prompt, Dpcli2025dpc}. 
Nevertheless, since the underlying model parameters remain unchanged, their adaptation capacity is still constrained by the fixed transformation dynamics of the pre-trained backbone. In contrast, parameter-efficient fine-tuning (PEFT) methods directly introduce lightweight trainable components into the parameter space, such as adapters \cite{Adaptershoulsby2019parameter}, low-rank updates \cite{Lorahu2022lora, liu2024dora}, or bias tuning \cite{Bitfitzaken2022bitfit}. As depicted in Fig.~\ref{Fig1}(b), these approaches enable efficient parameter adaptation without full fine-tuning. 
Although effective and parameter-efficient, the learned parameter updates are typically fixed after training, limiting their ability to adapt dynamically to individual visual inputs. Consequently, the connection between visual information and parameter adaptation remains indirect and loosely coupled, limiting the responsiveness of parameter updates to varying visual contexts.

\begin{figure*}[!t]
\centering
\includegraphics[width=7.1in]{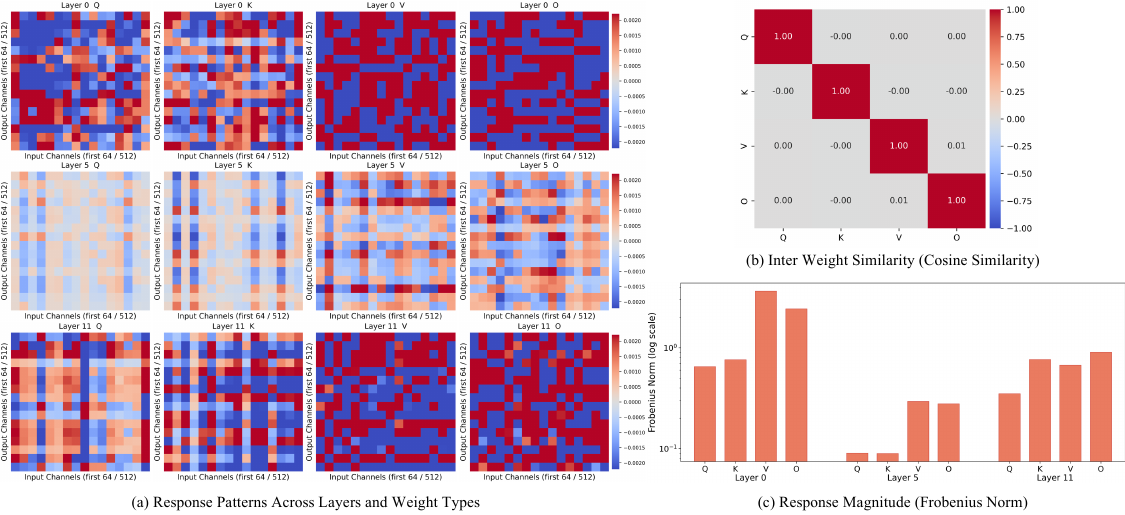}
\caption{Structural heterogeneity of visually induced updates in the CLIP text encoder under a shared feature-to-parameter mapping.
(a) Heatmaps of updates to the query, key, value, and output projections at layers 0, 5, and 11.
(b) Near-zero cosine similarities indicate distinct update directions across weight types.
(c) Frobenius norms reveal non-uniform update magnitudes across layers.}
\label{Fig2}
\end{figure*}

These limitations suggest that the fundamental challenge of vision-language adaptation lies not merely in increasing representation flexibility or parameter capacity, but in establishing an explicit mechanism that effectively bridges feature space and parameter space. 
Rather than relying solely on independently optimized adaptation parameters, task-relevant visual representations should be able to directly guide updates to the text encoder's parameters, allowing the model to reshape its internal computation according to visual context. 
Recent studies have begun to explore such direct feature-to-parameter interaction. 
For example, FATE \cite{Fatexu2025fate} uses a lightweight projector to map CLIP's visual features into updates to the text encoder's parameters, facilitating adaptation to new scenarios and demonstrating the effectiveness of directly bridging feature space and parameter space.
Nevertheless, this method implicitly adopts a homogeneity assumption, namely that a unified feature-to-parameter transformation is sufficient to modulate different Transformer layers and projection matrices despite their distinct functional roles. 
Such a design overlooks the intrinsic structural diversity of visually conditioned parameter adaptation and treats heterogeneous parameter groups as largely interchangeable entities, which may restrict the flexibility and expressiveness of parameter modulation.

Prior studies show that BERT layers encode different levels of linguistic information \cite{BERTtenney2019rediscovers}.
Analyses of LoRA and AdaLoRA further indicate that adaptation performance depends on the target attention projections and the allocation of adaptation capacity across modules and layers \cite{Lorahu2022lora,AdaLoRAzhang2023adaptive}.
To examine these structural differences under visual conditioning, we perform an empirical investigation of visually induced parameter updates produced by a homogeneous feature-to-parameter baseline, where visual representations are mapped to different target weights through a shared transformation, as illustrated in Fig.~\ref{Fig2}.
This analysis is conducted independently of WaMod, thereby avoiding the structural priors introduced by our weight-aware design.

Fig.~\ref{Fig2}(a) presents heatmaps of visually induced weight changes in the query, key, value, and output projection matrices across Transformer layers, revealing clear layer-dependent and weight-dependent characteristics.
Fig.~\ref{Fig2}(b) further shows weak off-diagonal cosine similarities between updates to different projection matrices, indicating distinct update directions across weight types, while the Frobenius norms in Fig.~\ref{Fig2}(c) vary substantially across Transformer layers, suggesting non-uniform modulation strengths along network depth.
Collectively, these observations reveal two complementary forms of structural heterogeneity, namely layer-wise heterogeneity in adaptation magnitude and weight-type-wise heterogeneity in update direction.
Importantly, these differences suggest that a shared feature-to-parameter mapping may not adequately capture the distinct adaptation requirements of different layers and weight types.
Therefore, forcing these parameter groups to share a unified transformation may limit the ability to explicitly capture and specialize their structural differences, motivating a more structure-aware parameter modulation mechanism.

We reformulate vision-language adaptation as a structure-aware parameter modulation problem, arguing that visual representations should interact with model parameters according to their inherent structural heterogeneity rather than through a homogeneous transformation. 
Based on this perspective, we propose WaMod, a visually conditioned weight-aware modulation paradigm that explicitly bridges feature space and parameter space through direct feature-to-parameter interaction. 
As illustrated in Fig.~\ref{Fig1}(c), WaMod transforms visual representations into adaptive parameter updates that are added to the frozen weights of the text encoder, allowing visual information to dynamically guide its internal transformations.
To accommodate the heterogeneous adaptation behaviors across Transformer layers and attention projection matrices, we further introduce a weight-aware modulator that generates specialized updates in a constrained low-rank form \cite{Lorahu2022lora} while allowing each parameter group to respond flexibly to the visual input.
Fig.~\ref{Fig1}(d) further presents the radar chart comparison across the 11 benchmark datasets. As shown in Table~\ref{table1}, WaMod achieves the highest HM on eight datasets and ties with MaPLe for the highest HM on Food101, highlighting its robust and balanced generalization ability.
The contributions of this work are summarized as follows:
\begin{itemize}
\item We empirically identify structural heterogeneity in parameter updates across Transformer layers and weight types. Based on this finding, we formulate vision-language adaptation as a structure-aware parameter modulation problem that explicitly accounts for these differences in parameter space.

\item We design a weight-aware modulator with a low-rank parameterization jointly indexed by layer and weight type, combining visually conditioned and learnable factors to generate specialized updates for the frozen text encoder.

\item Extensive experiments on multiple vision–language benchmarks demonstrate that WaMod achieves the best overall results among the compared methods, validating the effectiveness and robustness of the proposed cross-modal adaptation paradigm.
\end{itemize}

\section{RELATED WORK}
\subsection{Vision–Language Models}
Pre-trained vision-language models (VLMs) have established a unified paradigm for cross-modal representation learning by aligning visual perception with linguistic semantics. Representative models such as CLIP\cite{CLIPradford2021learning}, ALIGN\cite{ALIGNjia2021scaling} and BLIP\cite{Blipli2022blip} demonstrate that large-scale image-text pre-training can produce transferable representations with strong generalization across downstream tasks. 
Despite their strong generalization ability, adapting VLMs to new domains and tasks remains challenging under distribution shifts and task-specific semantic variations. 
Consequently, substantial research has focused on efficient adaptation strategies that preserve pre-trained knowledge while enabling flexible task transfer. Existing approaches can be broadly categorized into feature-space, parameter-space, and cross-space adaptation, among which our work focuses on structured interaction between feature representations and model parameters. 

\subsection{Feature-Space Adaptation}
Feature-space adaptation improves downstream performance by modifying input representations while keeping the pre-trained backbone unchanged. Prompt learning has emerged as a representative paradigm, where learnable context representations are introduced to steer the model toward task-relevant semantics. 
Representative methods include Context Optimization (CoOp)\cite{CoOpzhou2022learning}, which replaces manually designed prompts with continuous learnable tokens, while CoCoOp \cite{CoCoOpzhou2022conditional} further improves generalization by generating instance-aware prompts conditioned on visual features. 
DICE \cite{Dicelee2026dice} uses a sparse autoencoder to disentangle instance-level and class-level knowledge for prompt tuning.
MaPLe \cite{Maplekhattak2023maple} extends prompt learning to both visual and textual branches, enabling deeper multi-modal interaction and stronger cross-modal alignment. 
Dual-Prompt Collaboration \cite{Dpcli2025dpc} introduces parallel prompts to collaboratively optimize cross-modal representations. 
Wu et al. \cite{wu2025enhanced} further employ image-conditioned prompt initialization to enhance dynamic visual-semantic interaction.
NOODLE \cite{Noodlema2026noodle} uses knowledge from large language models to synthesize visual features for training learnable prompts.
Other researchers explore fine-grained multi-modal prompt learning by jointly optimizing visual and textual prompts to capture subtle cross-modal semantic relationships\cite{liu2025fine}. 
These methods demonstrate that prompt-based adaptation can effectively steer task-specific representations without modifying the pre-trained backbone. However, because the underlying model parameters remain fixed, feature-space adaptation primarily adjusts input semantics rather than the internal transformation dynamics of the model, which may limit its flexibility under substantial distribution shifts. In contrast, our work allows visual features to directly guide parameter adaptation, providing a more expressive adaptation mechanism.

\subsection{Parameter-Space Adaptation}
Parameter-space adaptation directly modifies model parameters while maintaining computational efficiency. Parameter-efficient fine-tuning (PEFT) methods introduce lightweight trainable components into pre-trained models, significantly reducing optimization cost compared with full fine-tuning. 
Representative approaches include adapters \cite{Adaptershoulsby2019parameter}, low-rank adaptation \cite{Lorahu2022lora} and BitFit \cite{Bitfitzaken2022bitfit}. 
More recently, researchers have explored structured parameter transformations for multi-modal adaptation. UniAdapter \cite{lu2024uniadapter} develops a unified adapter framework for efficient cross-modal transfer, while Cross-modal Adapter \cite{yang2024cross} injects multi-modal cues through lightweight adapter-based modules. Jiang et al. \cite{jiang2025cross} introduce weight-sharing mechanisms across modality-specific encoders to facilitate implicit parameter alignment. Peng et al. \cite{peng2025parameter} further propose hyperspherical parameter-efficient fine-tuning, employing structured block-diagonal transformations to update model parameters while preserving the geometry of pre-trained representations. Although these methods provide efficient parameter adaptation, the introduced parameters are typically randomly initialized and optimized primarily through gradient-based learning without explicit conditioning on task-specific input features. Consequently, the interaction between feature information and parameter updates remains indirect, which may limit the responsiveness and flexibility of parameter adaptation under varying visual contexts. In contrast, our method directly leverages visual features as input-dependent semantic cues to guide parameter modulation, establishing explicit feature-conditioned parameter modulation.

\begin{figure*}[!t]
\centering
\includegraphics[width=1\textwidth]{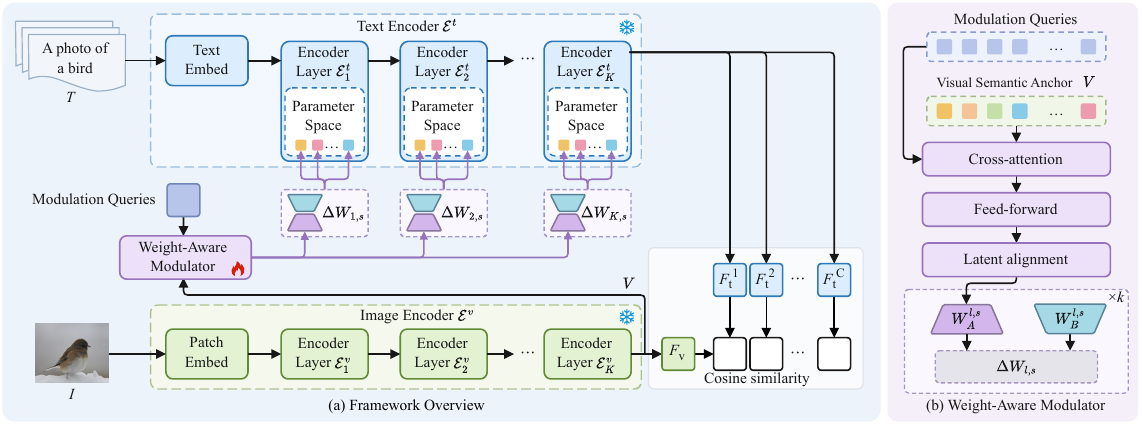}
\caption{Overview of WaMod and the weight-aware modulator.
(a) Framework overview. The frozen image encoder extracts visual features, which are combined with learnable modulation queries and fed into the weight-aware modulator to generate adaptive low-rank parameter updates for the frozen text encoder.
(b) Weight-aware modulator. Visual semantic anchor interacts with modulation queries through cross-attention, followed by feed-forward transformation and latent alignment. The resulting visually conditioned low-rank factor is combined with a learnable projection factor to construct parameter updates for different layers and attention weight types in the text encoder.}
\label{Fig3}
\end{figure*}

\subsection{Cross-Space Adaptation}
Cross-space adaptation explicitly connects feature representations with parameter generation to better exploit the cross-modal knowledge encoded in pre-trained VLMs.
At the representation level, MMRL++ \cite{Mmrlguo2026mmrlpp} uses a shared space to generate tokens for both visual and textual encoders and enhances token interactions across layers.
Cross-space methods extend this interaction to the parameter space by conditioning weight generation on feature representations.
This direction is related to HyperNetworks \cite{HyperNetworksha2017hypernetworks}, which generate the weights of a target network from learned representations and enable dynamic weight generation conditioned on the input and recurrent state.
For vision-language adaptation, FATE \cite{Fatexu2025fate} projects visual representations into the parameter space of the text encoder, demonstrating the effectiveness of feature-conditioned parameter adaptation and highlighting the potential of direct feature-to-parameter interaction.

Nevertheless, a unified feature-to-parameter mapping may overlook the structural heterogeneity across Transformer layers and weight types.
This can limit modulation flexibility across parameter groups with distinct functional roles.
To address this limitation, our work formulates feature-to-parameter adaptation as a structure-aware parameter modulation problem.
By performing weight-aware modulation according to the organization of Transformer layers and weight types, WaMod generates structured low-rank parameter updates conditioned on visual features, enabling more expressive and fine-grained cross-space adaptation.

\section{Methodology}
In this section, we present a detailed description of the overall framework of WaMod, as well as the design of the weight-aware modulator.

\subsection{CLIP}
Our method is built upon CLIP\cite{CLIPradford2021learning}, a representative pre-trained vision-language model that learns cross-modal alignment through large-scale image-text contrastive training. CLIP consists of an image encoder $\mathcal{E}^v$ and a text encoder $\mathcal{E}^t$, which project visual and textual inputs into a shared embedding space.
Given image and text inputs, CLIP measures their semantic correspondence using cosine similarities between their normalized representations. In this work, we adopt the ViT-B/16 backbone\cite{ViTdosovitskiy2021image} and keep the pre-trained image and text encoders frozen.

\subsubsection*{Image Encoder}
Given an input image $I \in \mathbb{R}^{H \times W \times 3}$, the ViT-based image encoder divides it into image patches and projects them into $d_v$-dimensional embeddings. A learnable class token $z_{\text{cls}}$ is then prepended to the patch embeddings:
\begin{equation}
Z_0 = [z_{\text{cls}}; \text{\textit{PatchEmbed}}(I)] + P_v,
\end{equation}
where $P_v \in \mathbb{R}^{(N_v+1) \times d_v}$ denotes positional embeddings, $N_v$ is the number of image patches, and $d_v$ is the hidden-state dimension of the image encoder. The resulting sequence is processed by $K$ Transformer blocks:
\begin{equation}
Z_{\ell} = \mathcal{E}^{v}_{\ell}(Z_{\ell-1}), \quad \ell = 1, 2, \dots, K.
\end{equation}
The class-token representation $Z_{\text{cls},K}$ in the final output sequence $Z_K$ is then projected into the shared embedding space:
\begin{equation}
F_v = \text{\textit{Proj}}_v(Z_{\text{cls}, K}),
\end{equation}
where $F_v \in \mathbb{R}^{d}$ denotes the global visual representation.

\subsubsection*{Text Encoder} 
Given a tokenized text sequence $T = (t_1, \dots, t_M)$, the text encoder maps the tokens into $h$-dimensional embeddings with positional encodings: 
\begin{equation} 
H_0 = \text{\textit{TextEmbed}}(T) + P_t, 
\end{equation} 
where $P_t \in \mathbb{R}^{M \times h}$ denotes the positional embeddings, $M$ is the text sequence length, and $h$ is the hidden dimension of the text encoder. The resulting representations are then forwarded through $K$ Transformer blocks:
\begin{equation} 
H_{\ell} = \mathcal{E}^{t}_{\ell}(H_{\ell-1}), \quad \ell = 1, \dots, K .
\end{equation} 
The representation of the end-of-text (eot) token is projected into the shared embedding space: 
\begin{equation} 
F_t = \text{\textit{Proj}}_t(H_{K}^{\text{eot}}), 
\end{equation} 
where $F_t \in \mathbb{R}^{d}$ denotes the global textual representation. The semantic alignment between visual and textual representations is measured using cosine similarity: 
\begin{equation} 
\mathrm{sim}(F_v, F_t) = \frac{F_v^\top F_t}{\|F_v\| \, \|F_t\|}. 
\end{equation} 
For zero-shot classification, we construct $C$ class-specific textual prompts $\{T^1, \dots, T^C\}$ and obtain their corresponding representations $\{F_t^1, \dots, F_t^C\}$. The probability of predicting class $y$ is computed by 
\begin{equation} 
p(y \mid F_v) = \frac{\exp(\mathrm{sim}(F_v, F_t^{y})/\tau)} {\sum_{i=1}^{C} \exp(\mathrm{sim}(F_v, F_t^{i})/\tau)}, 
\end{equation} 
where $\tau$ denotes the learnable temperature parameter.

\subsection{Visually Conditioned Weight-Aware Modulation}
The empirical analysis in Fig.~\ref{Fig2} reveals that visually induced parameter updates differ in magnitude across Transformer layers and in direction across weight types. These differences suggest that visual guidance should be tailored to the adaptation requirements of individual parameter groups, which a shared feature-to-parameter mapping may not adequately capture. To account for this structural heterogeneity, we introduce a visually conditioned weight-aware modulation scheme that directly transforms visual representations into adaptive parameter updates.
As illustrated in Fig.~\ref{Fig3}(a), given an input image $I$, its visual token sequence is first extracted from the frozen image encoder:
\begin{equation}
V = \mathcal{E}^{v}(I),
\end{equation}
where $V \in \mathbb{R}^{t \times d}$ is the resulting visual token sequence, and $t$ and $d$ denote its length and feature dimension. To establish direct feature-to-parameter interaction, we introduce a weight-aware modulator $\mathcal{M}(\cdot)$ that maps visual representations into adaptive parameter updates:
\begin{equation}
\Delta W = \mathcal{M}(V),
\label{Delta W}
\end{equation}
where $\Delta W \in \mathbb{R}^{h \times h}$ matches the dimensions of the target attention projection matrix $W$ in the text encoder.
To preserve the pre-trained parameterization of the text encoder while allowing controlled adaptation to visual inputs, the generated update is constrained to a low-rank form and incorporated into the original text-encoder parameter as:
\begin{equation}
\widetilde{W}=W+\Delta W,
\end{equation}
where $W \in \mathbb{R}^{h \times h}$ denotes the original weight matrix and $\widetilde{W} \in \mathbb{R}^{h \times h}$ denotes the visually conditioned weight used during forward propagation. In this way, WaMod formulates adaptation as a visually conditioned and parameter-specific modulation process, enabling the text branch to be refined in a structured manner while preserving the pre-trained semantic priors.

\subsection{Weight-Aware Modulator}
To generate updates tailored to individual parameter groups, the modulator must account for how different weights participate in textual computation and allow them to draw on different visual cues.
Each Transformer layer in the text encoder consists of a self-attention module and a feed-forward network (FFN). The self-attention module contains four projection matrices, namely $W_Q, W_K, W_V, W_O \in \mathbb{R}^{h \times h}$, while the FFN contains two weight matrices $W_1 \in \mathbb{R}^{4h \times h}$ and $W_2 \in \mathbb{R}^{h \times 4h}$.
The attention projections govern token interactions and information aggregation, whereas $W_1$ and $W_2$ perform token-wise feature transformations. These functional differences, together with the distinct update magnitudes and directions observed among attention weights in Fig.~\ref{Fig2}, motivate weight-specific modulation.

To introduce visual information into the parameter space according to these structural roles, we index each target attention weight by its Transformer layer $\ell \in \{1,\dots,K\}$ and weight type $s \in \{Q,K,V,O\}$.
The corresponding visually conditioned update is generated as:
\begin{equation}
\Delta W_{\ell,s} = \mathcal{M}_{\ell,s}(V),
\label{eq:weight_specific_mapping}
\end{equation}
where $\mathcal{M}_{\ell,s}$ denotes the modulation branch associated with the target weight $W_{\ell,s} \in \mathbb{R}^{h \times h}$.
This formulation specializes the overall mapping in Eq.~\eqref{Delta W} to individual parameter groups, with independent modulation branches for different weight types within each Transformer layer.

\begin{table*}[!t]
\caption{Performance comparison with representative methods under the base-to-novel generalization setting (results in \%).}
\label{table1}
\centering

\setlength{\tabcolsep}{4pt} 
\renewcommand{\arraystretch}{1.3}

\resizebox{0.99\textwidth}{!}{%
\begin{tabular}{l@{\hspace{0.5em}}r|ccc|ccc|ccc|ccc|ccc|ccc}
\toprule
\multicolumn{2}{l|}{\multirow{2.6}{*}{Methods}}
& \multicolumn{3}{c|}{Average}
& \multicolumn{3}{c|}{ImageNet}
& \multicolumn{3}{c|}{Caltech101}
& \multicolumn{3}{c|}{OxfordPets}
& \multicolumn{3}{c|}{StanfordCars}
& \multicolumn{3}{c}{Flowers102} \\
\cmidrule(lr){3-5}
\cmidrule(lr){6-8}
\cmidrule(lr){9-11}
\cmidrule(lr){12-14}
\cmidrule(lr){15-17}
\cmidrule(lr){18-20}

& & Base & Novel & HM
& Base & Novel & HM
& Base & Novel & HM
& Base & Novel & HM
& Base & Novel & HM
& Base & Novel & HM \\
\midrule

CLIP & \cite{CLIPradford2021learning}
& 69.34 & 74.22 & 71.70
& 72.43 & 68.14 & 70.22
& 96.84 & 94.00 & 95.40
& 91.17 & 97.26 & 94.12
& 63.37 & 74.89 & 68.65
& 72.08 & \textbf{77.80} & 74.83 \\

CoOp & \cite{CoOpzhou2022learning}
& 82.69 & 63.22 & 71.66
& 76.47 & 67.88 & 71.92
& 98.00 & 89.81 & 93.73
& 93.67 & 95.29 & 94.47
& 78.12 & 60.40 & 68.13
& 97.60 & 59.67 & 74.06 \\

CoCoOp & \cite{CoCoOpzhou2022conditional}
& 80.47 & 71.69 & 75.83
& 75.98 & 70.43 & 73.10
& 97.96 & 93.81 & 95.84
& 95.20 & 97.69 & 96.43
& 70.49 & 73.59 & 72.01
& 94.87 & 71.75 & 81.71 \\

KgCoOp & \cite{KgCoOpyao2023visual}
& 80.73 & 73.61 & 77.00
& 75.83 & 69.96 & 72.78
& 97.72 & 94.39 & 96.03
& 94.65 & 97.76 & 96.18
& 71.76 & 75.04 & 73.36
& 95.00 & 74.73 & 83.65 \\

MaPLe & \cite{Maplekhattak2023maple}
& 82.28 & 75.14 & 78.55
& 76.66 & 70.54 & 73.47
& 97.74 & 94.36 & 96.02
& 95.43 & 97.76 & 96.58
& 72.94 & 74.00 & 73.47
& 95.92 & 72.46 & 82.56 \\

ATPrompt$^\dagger$ & \cite{ATPromptli2025advancing}
& 82.68 & 68.04 & 74.65
& 76.27 & 70.60 & 73.33
& 97.95 & 93.63 & 95.74
& 94.77 & 96.59 & 95.67
& 77.43 & 66.55 & 71.58
& 97.44 & 67.52 & 79.77 \\

DeKg$^\dagger$ & \cite{DeKgli2025divergence}
& 82.59 & 74.93 & 78.57
& 76.65 & 69.66 & 72.99
& 98.13 & 95.09 & 96.59
& 95.00 & 97.71 & 96.34
& 76.31 & 75.27 & 75.79
& 97.72 & 74.04 & 84.25 \\

TextRefiner$^\dagger$ & \cite{TextRefinerxie2025textrefiner}
& 79.74 & 74.32 & 76.94
& 76.84 & 70.54 & 73.56
& 98.13 & 94.43 & 96.24
& 95.27 & 97.65 & 96.45
& 71.40 & 70.90 & 71.15
& 95.92 & 74.33 & 83.76 \\

FATE & \cite{Fatexu2025fate}
& 82.11 & 76.29 & 79.10
& 76.40 & \textbf{71.81} & \textbf{74.03}
& 98.17 & 95.13 & 96.63
& 95.12 & 98.04 & 96.56
& 71.98 & \textbf{75.82} & 73.85
& 95.98 & 75.73 & 84.66 \\

NOODLE$^\dagger$ & \cite{Noodlema2026noodle}
& 81.11 & 73.63 & 77.18
& 75.70 & 68.20 & 71.75
& 97.74 & 93.67 & 95.66
& 94.52 & 94.52 & 94.52
& 73.74 & 71.82 & 72.76
& 95.73 & 73.62 & 83.23 \\

DICE$^\dagger$ & \cite{Dicelee2026dice}
& 83.09 & 72.54 & 77.45
& 76.17 & 70.90 & 73.44
& \textbf{98.37} & 94.30 & 96.29
& 94.10 & 96.97 & 95.51
& 77.80 & 72.60 & 75.11
& \textbf{97.97} & 71.97 & 82.98 \\

\midrule
WaMod &
& \textbf{83.68} & \textbf{76.83} & \textbf{80.11}
& \textbf{77.30} & 70.57 & 73.78
& 98.23 & \textbf{95.43} & \textbf{96.81}
& \textbf{95.80} & \textbf{98.07} & \textbf{96.92}
& \textbf{79.40} & 75.53 & \textbf{77.42}
& 97.90 & 77.10 & \textbf{86.26} \\

\midrule
\multicolumn{2}{l|}{\multirow{2.6}{*}{Methods}}
& \multicolumn{3}{c|}{Food101}
& \multicolumn{3}{c|}{FGVCAircraft}
& \multicolumn{3}{c|}{SUN397}
& \multicolumn{3}{c|}{DTD}
& \multicolumn{3}{c|}{EuroSAT}
& \multicolumn{3}{c}{UCF101} \\
\cmidrule(lr){3-5}
\cmidrule(lr){6-8}
\cmidrule(lr){9-11}
\cmidrule(lr){12-14}
\cmidrule(lr){15-17}
\cmidrule(lr){18-20}

& & Base & Novel & HM
& Base & Novel & HM
& Base & Novel & HM
& Base & Novel & HM
& Base & Novel & HM
& Base & Novel & HM \\
\midrule

CLIP & \cite{CLIPradford2021learning}
& 90.10 & 91.22 & 90.66
& 27.19 & 36.29 & 31.09
& 69.36 & 75.35 & 72.23
& 53.24 & 59.90 & 56.37
& 56.48 & 64.05 & 60.03
& 70.53 & 77.50 & 73.85 \\

CoOp & \cite{CoOpzhou2022learning}
& 88.33 & 82.26 & 85.19
& 40.44 & 22.30 & 28.75
& 80.60 & 65.89 & 72.51
& 79.44 & 41.18 & 54.24
& 92.19 & 54.74 & 68.69
& 84.69 & 56.05 & 67.46 \\

CoCoOp & \cite{CoCoOpzhou2022conditional}
& 90.70 & 91.29 & 90.99
& 33.41 & 23.71 & 27.74
& 79.74 & 76.86 & 78.27
& 77.01 & 56.00 & 64.85
& 87.49 & 60.04 & 71.21
& 82.33 & 73.45 & 77.64 \\

KgCoOp & \cite{KgCoOpyao2023visual}
& 90.50 & 91.70 & 91.09
& 36.21 & 33.55 & 34.83
& 80.29 & 76.53 & 78.36
& 77.55 & 54.99 & 64.35
& 85.64 & 64.34 & 73.48
& 82.89 & 76.67 & 79.65 \\

MaPLe & \cite{Maplekhattak2023maple}
& 90.71 & \textbf{92.05} & \textbf{91.38}
& 37.44 & 35.61 & 36.50
& 80.82 & \textbf{78.70} & 79.75
& 80.36 & 59.18 & 68.16
& \textbf{94.07} & 73.23 & 82.35
& 83.00 & 78.66 & 80.77 \\

ATPrompt$^\dagger$ & \cite{ATPromptli2025advancing}
& 88.74 & 87.44 & 88.09
& 40.38 & 27.22 & 32.52
& 80.84 & 68.64 & 74.24
& 80.83 & 45.49 & 58.22
& 90.34 & 59.79 & 71.96
& 84.49 & 64.96 & 73.45 \\

DeKg$^\dagger$ & \cite{DeKgli2025divergence}
& 90.57 & 91.95 & 91.25
& 39.08 & 34.97 & 36.91
& 81.19 & 76.57 & 78.81
& 80.90 & 58.21 & 67.70
& 88.29 & 72.69 & 79.73
& 84.64 & 78.04 & 81.21 \\

TextRefiner$^\dagger$ & \cite{TextRefinerxie2025textrefiner}
& 90.88 & 91.43 & 91.15
& 35.35 & 35.87 & 35.61
& 80.96 & 76.49 & 78.66
& 75.35 & 58.09 & 65.60
& 74.57 & 72.82 & 73.68
& 82.52 & 75.01 & 78.59 \\

FATE & \cite{Fatexu2025fate}
& \textbf{90.91} & 91.54 & 91.22
& 38.69 & 35.72 & 37.15
& 80.92 & 77.87 & 79.37
& 79.24 & 61.21 & 69.07
& 92.04 & 77.67 & 84.25
& 83.81 & 78.67 & 81.16 \\

NOODLE$^\dagger$ & \cite{Noodlema2026noodle}
& 88.93 & 90.11 & 89.51
& 36.91 & \textbf{37.52} & 37.07
& 76.48 & 75.87 & 76.17
& 79.71 & 62.43 & 70.01
& 90.21 & 69.69 & 78.63
& 82.63 & 72.80 & 77.40 \\

DICE$^\dagger$ & \cite{Dicelee2026dice}
& 89.10 & 90.55 & 89.82
& \textbf{42.97} & 34.33 & \textbf{38.17}
& 80.73 & 74.00 & 77.22
& \textbf{81.37} & 55.67 & 66.11
& 91.33 & 63.07 & 74.61
& 84.33 & 73.80 & 78.71 \\

\midrule
WaMod &
& 90.77 & 92.00 & \textbf{91.38}
& 40.07 & 36.23 & 38.05
& \textbf{82.50} & \textbf{78.70} & \textbf{80.56}
& 80.40 & \textbf{63.03} & \textbf{70.67}
& 92.73 & \textbf{79.47} & \textbf{85.59}
& \textbf{85.40} & \textbf{79.00} & \textbf{82.08} \\

\bottomrule
\end{tabular}%
}
\end{table*}

Our weight-aware modulator adopts a decoder-style architecture with hidden dimension $h_p$, where $h_p \ll h \times h$.
As illustrated in Fig.~\ref{Fig3}(b), it consists of a cross-attention module, a feed-forward network, and a latent-alignment layer.
Given an input image, visual features extracted by the frozen image encoder provide the visual semantic anchor. 
The learnable modulation queries select relevant visual cues from this anchor through cross-attention, and the resulting representations are subsequently refined by the feed-forward network.
For each target parameter group, a latent-alignment layer then projects the intermediate representation from $h_p$ to $h \times r$, which is reshaped into a visually conditioned latent factor $W_A^{\ell,s} \in \mathbb{R}^{h \times r}$, where $r \ll h$ denotes the rank constraint.

To reach the target dimension $h \times h$, $k$ independent linear projections $W_B^{\ell,s} \in \mathbb{R}^{r \times h}$ are applied to the corresponding visual factors $W_A^{\ell,s}$, generating $k$ modulation weights $\Delta W_{\ell,s}$.
These projections learn distinct bases for the query, key, value, and output weights across Transformer layers through backpropagation and are shared across inputs, while $W_A^{\ell,s}$ captures variation across visual inputs.
Specifically, the parameter-specific mapping in Eq.~\eqref{eq:weight_specific_mapping} is implemented through the following low-rank factorization:
\begin{equation}
\Delta W_{\ell,s} = W_A^{\ell,s} W_B^{\ell,s},
\end{equation}
where $\Delta W_{\ell,s}$ denotes the generated low-rank parameter update, which is added to the corresponding frozen weight $W_{\ell,s}$ in the text encoder during forward propagation.
By combining visually conditioned factors with projection bases specialized by layer and weight type, the proposed modulator enables structured and fine-grained feature-to-parameter adaptation.

\section{EXPERIMENTS}

In this section, we evaluate the proposed WaMod under three generalization scenarios, including base-to-novel generalization, cross-dataset evaluation, and domain generalization, followed by comprehensive ablation studies to further investigate the effectiveness of the proposed method.

\subsection{Benchmark Setting}
\textbf{Datasets.}
For base-to-novel generalization, we evaluate WaMod on eleven datasets. These include ImageNet \cite{Imagenetdeng2009imagenet}, Caltech101 \cite{Caltech101fei2004learning}, OxfordPets \cite{OxfordPetsparkhi2012cats}, StanfordCars \cite{StanfordCarskrause20133d}, and Flowers102 \cite{Flowers102nilsback2008automated}. We also include Food101 \cite{Food101bossard2014food}, FGVCAircraft \cite{FGVCAircraftmaji2013fine}, SUN397 \cite{SUN397xiao2010sun}, UCF101 \cite{Ucf101soomro2012ucf101}, DTD \cite{DTDcimpoi2014describing}, and EuroSAT \cite{Eurosathelber2019eurosat}.
For cross-dataset evaluation, ImageNet serves as the source dataset, and the remaining ten datasets are used as targets.
For domain generalization, we use ImageNet as the source and evaluate on ImageNetV2 \cite{ImageNetV2recht2019imagenet}, ImageNet-Sketch \cite{ImageNet-Sketchwang2019learning}, ImageNet-A \cite{ImageNet-Ahendrycks2021natural}, and ImageNet-R \cite{ImageNet-Rhendrycks2021many}.

\textbf{Evaluation Protocols.}
We evaluate WaMod under three standard generalization settings. For base-to-novel generalization, each dataset is divided into base and novel classes, where the model is trained using a small number of labeled samples from the base categories and evaluated on both base and unseen novel classes. For cross-dataset evaluation, the model is trained on all 1000 ImageNet classes under a few-shot regime and directly transferred to other datasets without additional adaptation. For domain generalization, models trained on ImageNet are evaluated on several ImageNet-derived benchmarks with significant visual variations, without using any supervision from the target domains.

\textbf{Implementation Details.}
Following MaPLe \cite{Maplekhattak2023maple} and FATE \cite{Fatexu2025fate}, we adopt a 16-shot protocol with the pre-trained CLIP ViT-B/16 backbone. WaMod is trained using SGD with a learning rate of $3 \times 10^{-4}$, a batch size of 5, and cosine annealing. Training runs for 8,000 iterations for base-to-novel generalization and 1,600 iterations for cross-dataset evaluation.
We set $r=4$ and $h_p=512$, and initialize the modulation queries from $\mathcal{N}(0,1)$.
Experiments use a single NVIDIA RTX 3090 GPU, with results averaged over three random seeds. We report base and novel accuracies and their harmonic mean (HM) for base-to-novel generalization, and individual and average target accuracies for cross-dataset evaluation and domain generalization.

\subsection{Main Results}

\begin{table*}[!t]
\caption{
Comparison of the proposed method with recent approaches under the cross-dataset evaluation setting(results in \%).
}
\centering
\setlength{\tabcolsep}{3pt}
\renewcommand{\arraystretch}{1.3}
\resizebox{0.99\textwidth}{!}{%
\begin{tabular}{l@{\hspace{0.5em}}r|c|cccccccccc|c}
\toprule
\multicolumn{2}{l|}{\multirow{2.7}{*}{Methods}} & Source & \multicolumn{10}{c|}{Target} & \multirow{2.7}{*}{Average} \\
\cmidrule(lr){3-3}
\cmidrule(lr){4-13}
& & ImageNet & Caltech101 & OxfordPets & StanfordCars & Flowers102 & Food101 & FGVCAircraft & SUN397 & DTD & EuroSAT & UCF101 & \\
\midrule
CoOp & \cite{CoOpzhou2022learning} & 71.51 & 93.70 & 89.14 & 64.51 & 68.71 & 85.30 & 18.47 & 64.15 & 41.92 & 46.39 & 66.55 & 63.88 \\
CoCoOp & \cite{CoCoOpzhou2022conditional} & 71.02 & 94.43 & 90.14 & 65.32 & 71.88 & 86.06 & 22.94 & \textbf{67.36} & 45.73 & 45.37 & 68.21 & 65.74 \\
MaPLe & \cite{Maplekhattak2023maple} & 70.72 & 93.53 & 90.49 & 65.57 & 72.23 & 86.20 & 24.74 & 67.01 & 46.49 & 48.06 & 68.69 & 66.30 \\
PromptSRC & \cite{PromptSRCkhattak2023self} & 71.27 & 93.60 & 90.25 & 65.70 & 70.25 & 86.15 & 23.90 & 67.10 & 46.87 & 45.50 & 68.75 & 65.81 \\
ATPrompt$^\dagger$ & \cite{ATPromptli2025advancing} & 71.67 & 93.96 & 90.65 & 65.01 & 70.40 & 85.86 & 20.97 & 65.77 & 43.44 & 46.59 & \textbf{69.92} & 65.26 \\
FATE & \cite{Fatexu2025fate} & 71.47 & 94.14 & 90.52 & \textbf{66.02} & \textbf{72.33} & 86.09 & 25.12 & 67.13 & \textbf{46.99} & 47.87 & 68.77 & 66.50 \\
NOODLE$^\dagger$ & \cite{Noodlema2026noodle} & 71.17 & 93.55 & 90.32 & 65.08 & 69.39 & 86.25 & 22.38 & 65.60 & 43.14 & 50.74 & 69.05 & 65.55 \\
DICE$^\dagger$ & \cite{Dicelee2026dice}
& 72.03 & 93.03 & 89.50 & 64.37 & 70.90 & 85.57 & 20.40 & 66.00 & 42.90 & 49.50 & 67.70 & 64.99 \\
\midrule
WaMod & & \textbf{72.47} & \textbf{94.63} & \textbf{90.67} & 66.00 & 71.83 & \textbf{86.30} & \textbf{25.20} & 67.20 & 45.43 & \textbf{53.07} & 69.77 & \textbf{67.01} \\
\bottomrule
\end{tabular}%
}
\label{table2}
\end{table*}
\begin{table}[t]
\caption{
Performance comparison under the domain generalization setting on out-of-distribution datasets(results in \%).
}
\centering
\setlength{\tabcolsep}{5pt}
\renewcommand{\arraystretch}{1.3}
\resizebox{0.99\columnwidth}{!}{%
\begin{tabular}{l@{\hspace{0.5em}}r|c|cccc|c}
\toprule
\multicolumn{2}{l|}{\multirow{2.5}{*}{Methods}} & Source & \multicolumn{4}{c|}{Target} & \multirow{2.5}{*}{Average} \\
\cmidrule(lr){3-3}
\cmidrule(lr){4-7}
& & ImageNet & -V2 & -S & -A & -R & \\
\midrule
CLIP & \cite{CLIPradford2021learning} & 66.73 & 60.83 & 46.15 & 47.77 & 73.96 & 57.18 \\
CoOp & \cite{CoOpzhou2022learning} & 71.51 & 64.20 & 47.99 & 49.71 & 75.21 & 59.28 \\
CoCoOp & \cite{CoCoOpzhou2022conditional} & 71.02 & 64.07 & 48.75 & 50.63 & 76.18 & 59.91 \\
MaPLe & \cite{Maplekhattak2023maple} & 70.72 & 64.07 & 49.15 & 50.90 & 76.98 & 60.28 \\
ATPrompt$^\dagger$ & \cite{ATPromptli2025advancing} & 71.67 & 64.43 & 49.13 & 50.91 & 76.24 & 60.18 \\
FATE & \cite{Fatexu2025fate} & 71.47 & 64.08 & \textbf{49.58} & 50.99 & 77.12 & 60.44 \\
MMRL++ & \cite{Mmrlguo2026mmrlpp} & 71.87 & 64.67 & 49.30 & 51.00 & \textbf{77.43} & 60.60 \\
\midrule
WaMod & & \textbf{72.47} & \textbf{64.97} & 49.30 & \textbf{51.50} & 77.27 & \textbf{60.76} \\
\bottomrule
\end{tabular}%
}
\label{table3}
\end{table}

\textbf{Base-to-Novel Generalization.}
Table~\ref{table1} summarizes the performance comparison under the base-to-novel generalization setting across 11 image classification benchmarks. We compare WaMod with representative approaches, including CLIP \cite{CLIPradford2021learning}, CoOp \cite{CoOpzhou2022learning}, CoCoOp \cite{CoCoOpzhou2022conditional}, KgCoOp \cite{KgCoOpyao2023visual}, MaPLe \cite{Maplekhattak2023maple}, ATPrompt \cite{ATPromptli2025advancing}, DeKg \cite{DeKgli2025divergence}, TextRefiner \cite{TextRefinerxie2025textrefiner}, FATE \cite{Fatexu2025fate}, NOODLE \cite{Noodlema2026noodle}, and DICE \cite{Dicelee2026dice}. In Tables~\ref{table1}--\ref{table3}, $^\dagger$ marks the CoOp-based
configurations of NOODLE, DICE, ATPrompt, and TextRefiner, and the
KgCoOp-based configuration of DeKg.

WaMod achieves an overall HM of 80.11\%, corresponding to relative improvements of 1.28\% over FATE and 1.99\% over MaPLe. These gains are consistent with the benefit of adapting the text encoder according to both visual context and parameter structure. While MaPLe learns visual and textual prompts, WaMod directly conditions the text encoder's weights on visual features. Compared with FATE's shared mapping, the proposed modulator further allows different layers and weight types to receive specialized updates.
By learning modulation directly from visual representations, WaMod provides a flexible adaptation mechanism without requiring additional manual prompt design. Meanwhile, the low-rank formulation restricts the degrees of freedom of adaptation, which may help retain transferable representations when learning from limited base-class samples. WaMod achieves the highest HM on eight datasets and ties MaPLe on Food101. Its HM exceeds the mean HM of the eleven compared methods by 5.08\% in relative terms, supporting a favorable balance between base-class adaptation and novel-class generalization.

\textbf{Cross-dataset Evaluation.}
We train WaMod on ImageNet and transfer it to ten target datasets without additional adaptation. As shown in Table~\ref{table2}, WaMod achieves an average target accuracy of 67.01\%, representing a relative improvement of 2.30\% over the mean accuracy of the eight compared methods. The learned modulator generates updates from each target image, allowing the text encoder to respond to new visual contexts without further optimization. Its separate mappings for different parameter groups provide flexibility to incorporate visual cues according to the roles of the target weights.
WaMod outperforms FATE on seven of the ten target datasets, with particularly strong performance on EuroSAT. This result suggests that the learned modulation remains useful when transferring from natural images to remote sensing imagery. The improvements across several target datasets support the transferability of the proposed adaptation mechanism. However, WaMod remains below FATE on StanfordCars, Flowers102, and DTD, indicating that its benefits still depend on the characteristics of the target dataset.

\textbf{Domain Generalization.}
To assess robustness to distribution shifts, we directly evaluate models trained on ImageNet across four shifted variants without using target domain data during training. 
As shown in Table~\ref{table3}, WaMod achieves the highest average accuracy of 60.76\% among all compared methods, followed by MMRL++ \cite{Mmrlguo2026mmrlpp} at 60.60\%. 
These gains are consistent with the intended role of visually conditioned modulation under distribution shifts. Different attention projections can respond to different visual cues, allowing the text encoder's internal transformations to adjust to changes in the input.
The low-rank formulation also constrains the structure of these adjustments while retaining the original backbone weights as a reference. This combination may help accommodate unfamiliar visual appearances without unrestricted changes to the pre-trained parameterization. WaMod achieves the highest accuracy on ImageNetV2 and ImageNet-A, while remaining slightly below FATE on ImageNet-Sketch and MMRL++ on ImageNet-R. Across the four target domains, its average accuracy exceeds the mean of the seven compared methods by 1.78\% in relative terms, supporting improved generalization under diverse distribution shifts.

\subsection{Ablation Study}
In this section, we conduct ablation studies across all 11 datasets under the base-to-novel setting, reporting average base and novel accuracies and their harmonic mean. We examine heterogeneous modulation, generation and initialization strategies, modulation rank, target weight types, and injection depth.

\textbf{Heterogeneous modulation strategies.}
\begin{table}[t]
\centering
\small
\renewcommand{\arraystretch}{1.3}
\caption{Quantitative ablation results on heterogeneous modulation strategies.}
\resizebox{0.90\columnwidth}{!}{%
\begin{tabular}{c|cc|ccc}
\toprule
Variant & Layer & Weight & Base & Novel & HM \\
\midrule
Homogeneous  & $\times$     & $\times$     & 81.83 & 73.66 & 77.53 \\
Layer-aware  & $\checkmark$ & $\times$     & 81.78 & 73.69 & 77.52 \\
Weight-aware & $\times$     & $\checkmark$ & 81.77 & 74.06 & 77.72 \\
WaMod        & $\checkmark$ & $\checkmark$ & \textbf{83.68} & \textbf{76.83} & \textbf{80.11} \\
\bottomrule
\end{tabular}%
}
\label{table4}
\end{table}
We investigate structural heterogeneity across Transformer layers and weight types.
The homogeneous variant used in Fig.~\ref{Fig2} modulates different parameter groups through a shared mapping.
The layer-aware and weight-aware variants distinguish layers and weight types, respectively, whereas WaMod jointly models both dimensions.
As shown in Table~\ref{table4}, WaMod performs best across all three metrics, exceeding the homogeneous variant by 2.58 percentage points in HM.
The improvement of 3.17 percentage points on novel classes suggests benefits beyond base-class adaptation.
In contrast, modeling either dimension alone yields little improvement, suggesting that neither alone sufficiently captures the adaptation requirements of individual parameter groups.
By specializing updates for each combination of layer and weight type, WaMod uses visual information to modulate text encoder parameters according to their depth and functional roles, supporting the effectiveness of joint structural modulation.

\textbf{Generation strategy of modulation weights.}
\begin{table}[t]
\caption{Quantitative ablation results on generation strategy of modulation weights.}
\centering
\small
\renewcommand{\arraystretch}{1.3}
\resizebox{0.55\columnwidth}{!}{%
\begin{tabular}{c|ccc}
\toprule
Variant & Base & Novel & HM \\
\midrule
$W_A$ & \textbf{83.68} & \textbf{76.83} & \textbf{80.11} \\
$W_A, W_B$ & 82.32 & 74.54 & 78.24 \\
\bottomrule
\end{tabular}%
}
\label{table5}
\end{table}
We study different strategies for generating the modulation weights in our framework.
Specifically, we compare the proposed design that generates only the low-rank factor $W_A$ with a variant that uses two independent modulation queries to produce both $W_A$ and $W_B$.
As shown in Table~\ref{table5}, generating only $W_A$ consistently achieves the best performance across all evaluation metrics.
It improves HM by 1.87 percentage points over generating both $W_A$ and $W_B$, indicating that keeping $W_B$ as an independent learnable parameter provides a stable projection basis, while the visually conditioned $W_A$ adapts the modulation to different inputs.
In contrast, generating both factors from visual features may introduce excessive variability into the resulting weight updates, slightly weakening the effectiveness of the modulation mechanism.

\begin{figure}[!t]
\centering
\includegraphics[width=0.95\columnwidth]{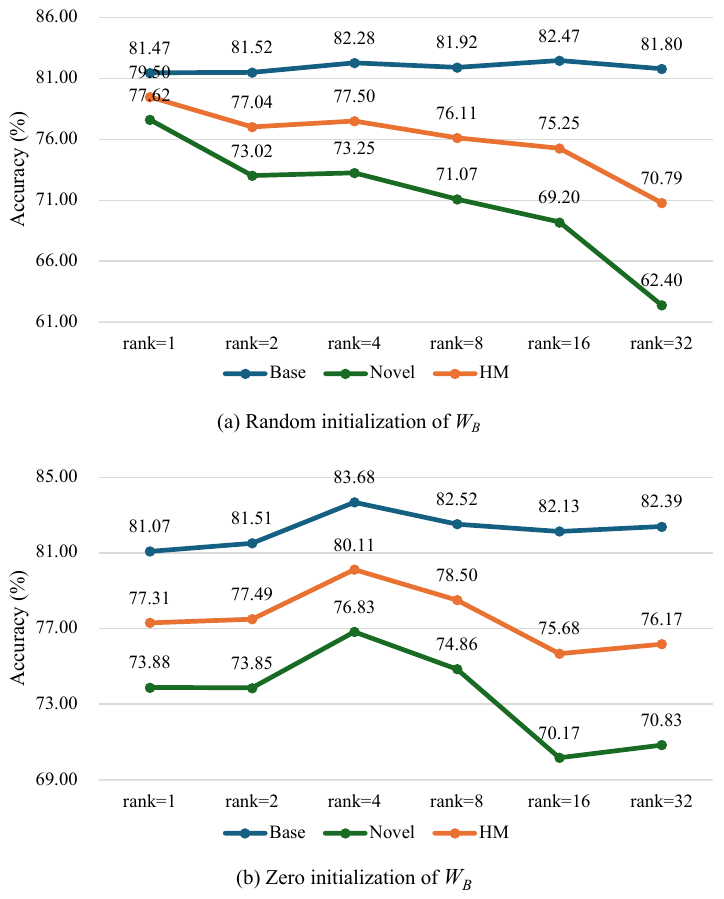}
\caption{Quantitative ablation studies on the initialization strategy of $W_B$ and the rank of the modulation weights. Subplots (a) and (b) show the results with random and zero initialization of $W_B$, respectively.}
\label{Fig4}
\end{figure}

\textbf{Initialization strategy of \(W_B\).}
We further investigate random and zero initialization of $W_B$ while keeping the remaining settings unchanged. As shown in Fig.~\ref{Fig4}(a) and (b), zero initialization achieves higher HM at five of the six evaluated ranks, with its best HM reaching 80.11\%, exceeding the best result of random initialization by 0.61 percentage points.
This suggests that initializing $W_B$ from zero provides a more stable starting point for optimization, allowing the visually conditioned modulation to gradually adjust the parameter space during training.
In contrast, random initialization may introduce unnecessary perturbations to the modulation weights, which can weaken the effectiveness of the adaptation process.

\textbf{Rank of modulation weights.}
We analyze the effect of the modulation rank on the trade-off between expressive capacity and adaptation stability.
The results in Fig.~\ref{Fig4} show that zero initialization achieves the best performance at $r=4$, whereas random initialization yields the highest HM at $r=1$.
Under zero initialization, HM improves as the rank increases from 1 to 4, suggesting that the modulation benefits from stronger expressive capacity.
However, further increasing the rank generally reduces HM, despite a slight recovery at $r=32$, suggesting that excessive degrees of freedom may impair optimization stability and generalization.
These results suggest that the appropriate modulation rank depends on the initialization strategy, with $r=4$ and zero initialization providing the best overall performance under the evaluated setting, although this configuration may require calibration for other tasks.

\textbf{Type of modulation weights.} 
Furthermore, we investigate different target weight combinations within the text Transformer, including the attention projections q, k, v, and o, as well as the MLP layers (m). 
As shown in Table~\ref{table6}, jointly modulating all attention projections (qkvo) achieves the best overall performance across Base, Novel, and HM. 
In contrast, modulating only the MLP layers or further including them in qkvom leads to substantial degradation, particularly on novel classes, with relative HM reductions of 15.82\% and 10.90\%, respectively, compared with qkvo.
This may be because MLP layers are less directly involved in cross-modal interaction, and excessive modulation may therefore disturb the semantic representations learned during pre-training.
Partial attention configurations such as qkv and qk also perform worse than qkvo, supporting that focusing modulation on the full attention projections provides the most effective adaptation among the evaluated configurations.
These findings are established on CLIP-based image classification benchmarks; the effectiveness of WaMod and the appropriate target weight groups for other vision-language backbones and downstream tasks remain to be explored, particularly given their different parameter organizations.

\begin{table}[t]
\centering
\small
\renewcommand{\arraystretch}{1.3}
\caption{Quantitative ablation results on type of modulation weights.}
\resizebox{0.55\columnwidth}{!}{%
\begin{tabular}{c|ccc}
\toprule
Variant & Base & Novel & HM \\
\midrule
qkvom & 81.11 & 63.74 & 71.38 \\
qkvo & \textbf{83.68} & \textbf{76.83} & \textbf{80.11} \\
qkv & 81.75 & 74.22 & 77.81 \\
qk & 80.30 & 73.93 & 76.98 \\
m & 81.88 & 57.33 & 67.44 \\
\bottomrule
\end{tabular}%
}
\label{table6}
\end{table}
\begin{table}[t]
\centering
\small
\renewcommand{\arraystretch}{1.3}
\caption{Quantitative ablation results on depth of modulation.}
\resizebox{0.55\columnwidth}{!}{%
\begin{tabular}{c|ccc}
\toprule
Variant & Base & Novel & HM \\
\midrule
3 & 81.78 & 74.05 & 77.72 \\
6 & 81.84 & 74.23 & 77.85 \\
9 & 81.85 & 74.55 & 78.03 \\
12 & \textbf{83.68} & \textbf{76.83} & \textbf{80.11} \\
\bottomrule
\end{tabular}%
}
\label{table7}
\end{table}

\textbf{Depth of modulation.}
Finally, we investigate how the depth of modulation affects model performance by injecting the modulation weights into different numbers of Transformer layers in the CLIP text encoder. 
Specifically, we vary the number of modulated layers from shallow to deep settings and report the results in Table~\ref{table7}.
As the injection depth increases, performance generally improves, particularly on novel classes and HM. Modulating only 3 layers yields an HM of 77.72\%, compared with 80.11\% when all 12 layers are modulated, suggesting that shallow modulation cannot sufficiently influence the higher-level semantic representations. 
As more layers are modulated, the model is able to progressively incorporate visual guidance across the hierarchical representations of the text encoder, leading to better cross-modal alignment.
The best performance is achieved when all 12 layers are modulated, supporting the effectiveness of full-depth modulation under the current setting.
Nevertheless, injection depth, together with modulation rank and target weight groups, remains manually configured and may require task-specific calibration. Developing adaptive strategies to select these configurations could further improve the flexibility and practicality of the framework.

\section{DISCUSSION and CONCLUSION} 
In this work, we revisit vision–language adaptation from the perspective of bridging feature space and parameter space. 
Prompt-based methods primarily adapt representations, whereas weight-based PEFT methods optimize parameter updates, often without explicitly modeling heterogeneous adaptation behaviors across Transformer layers and weight types.
Based on our empirical analysis of structural heterogeneity, we formulate vision-language adaptation as a structure-aware parameter modulation problem and propose WaMod, a visually conditioned weight-aware modulation framework.
To this end, we design a weight-aware modulator with a low-rank parameterization jointly indexed by layer and weight type, generating visually conditioned updates to dynamically adapt multiple weight groups in the CLIP text encoder.
Comprehensive experiments under base-to-novel generalization, cross-dataset evaluation, and domain generalization consistently demonstrate the effectiveness and robustness of WaMod. 
The ablation studies further show the benefits of jointly modeling differences across layers and weight types, highlighting the importance of structure-aware modulation over a uniform adaptation strategy.
These results suggest that explicitly modeling parameter-space heterogeneity provides a promising direction for more flexible and generalizable vision-language adaptation.

\bibliographystyle{IEEEtran}
\bibliography{WaMod}

\begin{IEEEbiographynophoto}{Zhuoqun Zhang}
received the M.S. degree in optoelectronic information engineering
from Taiyuan University of Science and Technology, Taiyuan, China,
in 2025. He is currently pursuing the Ph.D. degree with the School
of Communication and Information Engineering, Shanghai University,
Shanghai, China. His research interests include computer vision, deep learning and vision-language
models.
\end{IEEEbiographynophoto}

\begin{IEEEbiographynophoto}{Zhengqin Xu}
received the Ph.D. degree from Wuhan University of Science and Technology,
Wuhan, China, in 2022. His research interests include computer vision,
machine learning, low-rank modeling, and parameter-efficient fine-tuning.
\end{IEEEbiographynophoto}

\begin{IEEEbiographynophoto}{Junxin Lu}
received the Ph.D. degree in the Pattern
Recognition and Machine Learning Research Group,
School of Computer Science and Technology, East
China Normal University, Shanghai, China in 2026. He is
currently a Lecturer with the School of Communica
tion and Information Engineering, Shanghai Univer
sity. His research interests include computer vision, 
machine learning, and anomaly detection
\end{IEEEbiographynophoto}

\begin{IEEEbiographynophoto}{Dan Zeng}
\textbf{\textit{(Senior Member, IEEE)}}
received the Ph.D. degree in circuits and systems from the University of Science and Technology of China, Hefei, China, in 2008. She is currently a Full Professor and the Head of the Department of Communication Engineering, Shanghai University, Shanghai, China. She is also a Distinguished Professor with the Ministry of Education's Changjiang Scholars Program. She is a member of the IEEE Technical Committees on Multimedia Systems and Applications and Multimedia Signal Processing, and a member of the Youth Working Committees of the China Institute of Communications and the China Society of Image and Graphics. She serves as the Vice Chair of the IEEE Technical Committee on Multimedia Communications and an Editorial Board Member for IEEE Transactions on Multimedia and IEEE Transactions on Circuits and Systems for Video Technology. She served as the Technical Program Chair for the 23rd and 24th IEEE International Workshop on Multimedia Signal Processing (MMSP) and the Program Chair for IEEE MMSP 2024.
\end{IEEEbiographynophoto}

\end{document}